\documentclass[letterpaper]{article} % DO NOT CHANGE THIS
\usepackage[preprint]{aaai2027}  % DO NOT CHANGE THIS
\copyrighttext{Accepted at the 41st Annual AAAI Conference on Artificial Intelligence (AAAI-27).}
\usepackage[hyphens]{url}  % DO NOT CHANGE THIS
\usepackage{graphicx} % DO NOT CHANGE THIS
\usepackage{natbib}  % DO NOT CHANGE THIS AND DO NOT ADD ANY OPTIONS TO IT
\usepackage{caption} % DO NOT CHANGE THIS AND DO NOT ADD ANY OPTIONS TO IT
\usepackage{algorithm}
\usepackage{algorithmic}

\usepackage{newfloat}
\usepackage{listings}
\usepackage{multirow}
\DeclareCaptionStyle{ruled}{labelfont=normalfont,labelsep=colon,strut=off} % DO NOT CHANGE THIS
\floatstyle{ruled}
\newfloat{listing}{tb}{lst}{}
\floatname{listing}{Listing}

\usepackage{booktabs}

\title{Toward Living Surveys: A Typed Relation Graph for\\Generating and Updating Literature Reviews}
\author{
    Minh Nguyen,
    Vinayshekhar Bannihatti Kumar,
    Rashmi Gangadharaiah
}
\affiliations{
    Amazon Web Services\\
    \{minhnv, vinayshk, rgangad\}@amazon.com
}

\begin{document}

\maketitle

\begin{abstract}
Automatic survey generation is typically cast as multi-document summarization: each paper is compressed into a summary before writing, the relations between papers are never represented, and the survey must be regenerated from scratch whenever the literature moves. We present LiveSurvey, which represents a body of work as a typed relation graph. Its nodes are papers with their key claims, its edges are relations between papers. The graph drives the writing: its communities organize the papers into sections and subsections, its stated relations supply the comparisons between papers, and each paper is written from its own source pages. Because the representation is an explicit graph, the survey becomes \emph{living}: a new paper enters as a node, is placed in the structure through its relations, and only the affected parts are rewritten. On Bloom-Eval, LiveSurvey achieves state-of-the-art performance, with the largest gains in topic coverage, citation faithfulness, and the higher-order levels of critical analysis and creation. On ResearchQA, its generated surveys cover the most rubric items in every category, answering researchers' questions better than those of prior systems. Updating a survey with a new paper takes about 4\% of the model tokens and a quarter of the time of regenerating it, and its quality stays close to that of a regeneration over many sequential updates.
\end{abstract}

\begin{links}
    \link{Code:}{https://github.com/minhhdvn/LiveSurvey}
\end{links}

\section{1 Introduction}

As the scientific literature grows faster than any researcher can follow, the literature survey has become both more necessary and more expensive to produce. A survey is valuable because it synthesizes: it organizes a field into themes and makes explicit how the works relate, what builds on what, what improves on what, and what motivated a line of research. Since large language models (LLMs) became capable of fluent long-form generation, automatic survey generation (ASG) has moved in little over a year from a single proof of concept \citep{wang2024autosurvey} to dozens of systems and several dedicated benchmarks \citep{yan2025surveyforge,liang2025surveyx,wang2025llm}.

The ease of generation has created a problem for the community. Producing a plausible-looking survey has become cheap while verifying one has not, leading to what has been called an ``epistemic pollution'' of the scholarly record \citep{ma2026toward} and, more pointedly, a ``survey-paper DDoS attack'' on the research community \citep{lin2026stop}. Two failure modes are at the heart of this risk. First, generated surveys frequently hallucinate or misattribute citations, so a reader cannot trust that a cited claim is supported by the cited work. \citet{asai2024openscholar} report that GPT-4o fabricates citations 78\% to 90\% of the time, and \citet{zhang2025hiscibench} document a large gap between perceived quality and citation verifiability. Second, they tend to summarize instead of synthesizing: they list what each paper does without stating how the papers relate. Prior systems also often produce one-shot artifacts: a survey is stale as soon as the literature moves, and keeping it current means regenerating it from scratch. \citet{lin2026stop} argue for continuously maintained ``living surveys'' that track progress as a field evolves, and \citet{fok2025toward} document empirically how laborious it is for human authors to update review articles. A living survey has to absorb several kinds of change: newly published papers, revised or retracted sources, and shifts in a field's consensus. We address the first and ask: \emph{can a survey stay current as papers arrive without losing quality?}

\begin{figure*}[t]
\centering
\includegraphics[width=\textwidth]{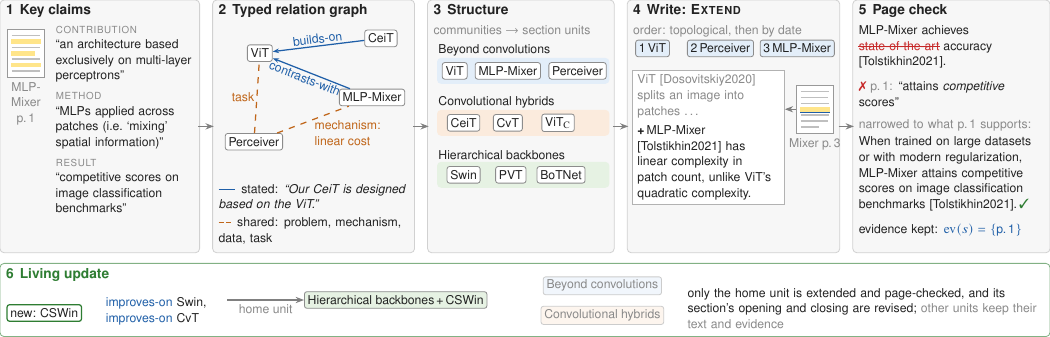}
\caption{LiveSurvey on an illustrative example from the vision transformer literature: (1) key claims are read from each paper's pages, (2) papers are linked by stated and shared relations, (3) communities of the graph form the section units, (4) each unit is written paper by paper in topological order, (5) each cited sentence is checked against the pages of the papers it cites, and (6) a new paper is written into its home unit, while the other units keep their text and evidence.}
\label{fig:overview}
\end{figure*}

We argue that both problems, unfaithful synthesis and the inability to stay current, come from one design choice shared by almost all prior systems: each source paper is compressed into a form of summary before writing, and the relations between papers, which a survey exists to convey, are never represented explicitly. Synthesis is instead expected to emerge from placing several such summaries in one context \citep{wang2024autosurvey,yan2025surveyforge,bao2025surveygen,liang2025surveyx,wang2025llm,go2026lira,liu2026mvss}. Once details are compressed away, a system can neither ground fine-grained comparisons nor update a survey efficiently, because there is no persistent, relation-aware representation to update. We instead build an explicit \emph{typed relation graph} over the papers. Its nodes are papers with their key claims. Its edges are of two kinds: the relations a paper itself states about the works it cites (e.g., \emph{improves-on}, \emph{motivated-by}), each with the sentence that states it, and what two papers share (e.g., same problem, mechanism). This one representation does three jobs. (i)~\mbox{\textbf{Structure:}} sections and subsections come from communities of the graph, so the organization follows the evidence instead of a guessed outline. (ii)~\textbf{Synthesis:} each paper is written into its unit from its own source pages together with the relations it states to the papers already written, so a comparison such as ``\emph{B improves on A}'' rests on what B itself says. (iii)~\textbf{Living updates:} a new paper enters as a node and is placed in the structure through its relations; only the affected parts are rewritten, and the result should match a survey written from scratch on the same papers.

Our contributions are threefold. First, we reformulate ASG as building and maintaining a typed relation graph over papers that structures the survey, grounds its synthesis, and makes it a living document. Second, we make faithfulness part of construction: each cited sentence is checked against the source pages of the papers it cites, and the pages that support it are kept as evidence. Third, with the same paper pools and backbone for all systems, LiveSurvey has the state-of-the-art performance on Bloom-Eval and ResearchQA, and an update with one new paper costs 4\% of the tokens and a quarter of the time of a regeneration at the same quality.

\section{2 Problem Formulation}
\label{sec:problem}

\paragraph{Task.}
Given a survey topic $t$, the goal is to produce a structured, citation-grounded literature survey of the research relevant to $t$ and to keep it current as new work appears.

\paragraph{Inputs.}
A pool of papers $P=\{p_1,\dots,p_N\}$ relevant to $t$, either given or collected by a search engine, where each $p_i$ carries a bibliographic citation key $\mathrm{key}_i$ and its content: title, abstract, and the full text when it is available.

\paragraph{Output.}
A survey is an ordered set of sections \mbox{$S=(s_1,\dots,s_K)$}, each $s_j=(h_j, b_j)$ with a heading $h_j$, and a body $b_j$ containing in-text citations to papers in $P$; a section may itself be divided into ordered subsections of the same form. We seek an $S$ that is \emph{faithful} (every citation is supported by the cited paper and every claim is grounded in its source) and \emph{synthesized} (cross-paper relationships are stated explicitly rather than left implicit).

\paragraph{Updates.}
Given a survey $S$ over papers $P$ and a newly published paper $p$, an update produces a survey $S'$ over \mbox{$P \cup \{p\}$} such that (i) $p$ is covered where it belongs, (ii) the parts of $S$ that $p$ does not affect stay unchanged, and (iii) $S'$ is as good as a survey generated from scratch on \mbox{$P \cup \{p\}$}, at a fraction of its cost. Revised and retracted sources and shifts in consensus are beyond the scope of this work.

\section{3 Proposed Approach}

LiveSurvey makes a typed relation graph $G=(V,E)$ the operating representation of the survey: every stage either builds $G$ or reads from it (Figure~\ref{fig:overview}). We formalize the pipeline as a composition of four main operators:
\begin{equation}
\begin{array}{ll}
\mbox{(nodes)}     & C_p \leftarrow \textsc{Claims}(p) \\[2pt]
\mbox{(edges)}     & E_p \leftarrow \textsc{Stated}(p, P) \cup \textsc{Shared}(p, P) \\[2pt]
\mbox{(structure)} & \mathcal{U} \leftarrow \textsc{Structure}(G) \\[2pt]
\mbox{(write)}     & S' \leftarrow \textsc{Write}(S,\, p,\, G)
\end{array}
\label{eq:ops}
\end{equation}
All operators except $\textsc{Structure}$ are applied to each paper $p \in P$, and $E=\bigcup_{p} E_p$. Here $\textsc{Claims}$ turns a paper $p$ into its key claims $C_p$; $\textsc{Stated}$ collects the relations $p$ states about the papers of $P$ it cites, and $\textsc{Shared}$ shows what $p$ has in common with other papers of $P$; $\textsc{Structure}$ partitions $G$ into the survey's set of section and subsection units $\mathcal{U}$; $\textsc{Write}$ writes a single paper $p$ into a survey $S$, returning the survey $S'$ in which the units $p$ belongs to have been extended to cover it.

\subsection{3.1 Typed Relation Graph}
\label{sec:graph}

The graph $G=(V,E)$ has the papers as nodes, each with its key claims, and two kinds of typed edges, both grounded in the papers' own text: \emph{stated relations}, which a paper states about the works it cites, and \emph{shared relations}, which are derived from the key claims of two papers and record what they have in common.

\paragraph{Node construction.}
$C_p \leftarrow \textsc{Claims}(p)$ reads a paper one page at a time. For each page $g_\ell$ of $p=(g_1,\dots,g_L)$, a vision-language model reads the page together with the claims extracted from earlier pages and marks its key claims:
\begin{equation}
C_p^{(\ell)} \leftarrow C_p^{(\ell-1)} \cup \textsc{Extract}\big(g_\ell,\, C_p^{(\ell-1)}\big).
\label{eq:claims-page}
\end{equation}
A key claim is one of seven kinds (contribution, method, result, limitation, future work, definition, setting) and stays in the paper's own words, located on its page. Extraction is selective, as a careful reader is: background, implementation details and statements about other works are not key claims of the paper. Self-stated limitations and future work are kept; they ground the survey's open problems.

\paragraph{Stated relations.}
$\textsc{Stated}(p, P)$ collects what $p$ itself says about the papers of $P$ it cites. The sentences in which $p$ cites or names one of them are read on $p$'s own pages and classified into typed, directed relations of eight types: \emph{builds-on}, \emph{improves-on}, \emph{motivated-by}, \emph{uses}, \emph{contrasts-with}, \emph{corroborates}, \emph{analyzes}, and \emph{special-case-of}. Each relation must quote the words that state what the subject does with the object; a paper that only describes a work states no relation to it.

\paragraph{Shared relations.}
Two papers can be closely related without either one saying so. $\textsc{Shared}(p, P)$ compares the key claims of $p$ with those of other papers of $P$: the papers linked to $p$ by a citation or a stated relation, and the papers whose key claims are most similar to those of $p$ in an embedding space. On each of five dimensions (problem, mechanism, component, data, and task), it records what the two papers share, if anything, as a short phrase at a narrow, middle or broad level; for example, two vision models that both process images as sequences of patches share a mechanism at the middle level. Every shared value must be backed by key claims of both papers. Shared relations play a key role in shaping the survey's structure (Section~3.2).

\subsection{3.2 Section Structure Prediction}
\label{sec:structure}

With the graph in hand, \mbox{$\mathcal{U} \leftarrow \textsc{Structure}(G)$} organizes the surveyed papers into a two-level set of section/subsection units, each unit \mbox{$u=(h_u,d_u,P_u)$} with a heading, a scope descriptor, and an assigned paper set $P_u\subseteq V$. This is a central point of departure from prior systems, which generate an outline mostly from an LLM's parametric impression of a field, with no explicit basis for why one grouping is chosen over another.

Because the papers and their relations are already represented in $G$, we instead compute how the literature actually clusters. Each pair of papers $p,q$ is weighted by its shared relations and boosted by its stated relations:
\begin{equation}
w(p,q) = \big(1+\beta_{pq}\big) \sum_{d \in \mathcal{D}_{pq}} \lambda_d \Big(\frac{\log (N/n_d)}{\log (N/2)}\Big)^{\kappa},
\label{eq:weight}
\end{equation}
where $\mathcal{D}_{pq}$ holds the dimensions on which $p$ and $q$ share a narrow or middle value, $\lambda_d$ weights that value's level (narrow above middle), the second factor discounts a value that $n_d$ of the $N$ pool papers share ($\kappa>0$), so that common ground such as a widely used task does not dominate, and $\beta_{pq}$ is a bounded boost from the stated relations between $p$ and $q$. We partition the weighted graph with the Leiden algorithm~\citep{traag2019louvain}, keeping across resolutions the partition whose units are most balanced within a unit capacity $n_{\max}$. A second pass over the units forms candidate sections. 

A language model then turns these candidates into the survey outline: it names each unit, writes its scope, finalizes the unit groups into sections, seeing each proposed unit with the values its papers share and the stated relations among them.

\subsection{3.3 Graph-based Content Writing}
\label{sec:writing}

The write operator takes a survey and a single paper, \mbox{$S' \leftarrow \textsc{Write}(S, p, G)$}, and returns the survey with the unit $p$ belongs to extended to cover it. Within a unit, papers are written one at a time in topological order along their stated relations, with ties broken by publication date, so that a paper comes after the work it builds on, is motivated by, or improves on. Take a unit $u$ with ordered papers $(p_1,\dots,p_n)$ and let $b_u^{(k)}$ denote its body once the first $k$ of them have been written ($b_u^{(0)}$ is empty). Writing $p_k$ extends
\begin{equation}
b_u^{(k)} \leftarrow \textsc{Extend}\big(b_u^{(k-1)},\, p_k,\, E^{-}_{p_k}\big),
\label{eq:write-rec}
\end{equation}
where $E^{-}_{p_k}$ holds the stated relations between $p_k$ and the papers $\{p_1,\dots,p_{k-1}\}$ already written, each with the sentence that states it. $\textsc{Extend}$ works from these relations and from the key claims of $p_k$, marked on its source pages; working from the paper's own pages lets the text draw on more context and detail when needed. Each paper is also assigned a tier (lead, supporting, or instance) that sets how much space it takes. Once the main sections are written, the survey's abstract, introduction, and conclusion can be abstracted from their contents accordingly.

\paragraph{Grounded future directions.}
A survey's value depends heavily on its outlook, yet this is exactly where generated surveys are most prone to hallucinate plausible-sounding but unsupported directions. We therefore gather the self-stated limitation and future-work claims retained during node construction across the surveyed papers. We keep only open frontiers, i.e., the limitation and future-work claims of papers that no later paper in the pool builds on or is motivated by. Directions are then written from these claims, grouped by the challenges they address. Each proposed direction is thus traceable to specific papers' own statements of what remains open, so the outlook is as attributable as the rest of the survey.

\paragraph{Page check.}
Finally, $\textsc{Check}$ verifies each cited sentence against the source pages of the papers it cites: every statement in it must be backed by a quote found on those pages, which are kept as its evidence. A sentence that fails is narrowed to what its pages support, or removed.

\subsection{3.4 Living Updates}
\label{sec:living}

A survey is stale the moment the literature moves, and the community has called for surveys that stay current as a field evolves~\citep{lin2026stop,fok2025toward}. Because the survey rests on a graph rather than fixed text, keeping it current is a local operation on $G$ rather than a regeneration from scratch. An update takes one or more new papers $P^{+}$ and changes the survey only as much as they require (Algorithm~\ref{alg:update}).

\begin{algorithm}[t]
\caption{$\textsc{Update}(S, P^{+})$: update $S$ with new papers $P^{+}$}
\label{alg:update}
\begin{algorithmic}[1]
\STATE \textbf{Input:} survey $S$ with units $\mathcal{U}$ over $G=(V,E)$; new papers $P^{+}$
\STATE \textbf{Output:} updated survey $S'$
\FOR{$p \in P^{+}$}
  \STATE $C_p \leftarrow \textsc{Claims}(p)$
  \STATE $E_p \leftarrow \textsc{Stated}(p, V \cup P^{+}) \cup \textsc{Shared}(p, V \cup P^{+})$
\ENDFOR
\STATE $G \leftarrow \big(V \cup P^{+},\; E \cup \textstyle\bigcup_{p} E_p\big)$
\STATE $\mathcal{U}' \leftarrow \textsc{Edit}\big(\mathcal{U}, P^{+}, \textsc{Structure}(G)\big)$
\FOR{each unit $u \in \mathcal{U}'$ that received new papers}
  \FOR{$p \in P_u \cap P^{+}$ in topological order}
    \STATE $S \leftarrow \textsc{Write}(S, p, G)$
  \ENDFOR
\ENDFOR
\STATE write the new, split and merged units of $\mathcal{U}'$ from their papers
\STATE \textbf{return} $S' \leftarrow \textsc{Check}(S)$
\end{algorithmic}
\end{algorithm}

\paragraph{Graph.} New papers enter $G$ through the same operators as the initial pool. Papers already in the pool cannot cite a newer one, so the new stated relations all come from the new papers.

\paragraph{Structure.} $\textsc{Structure}$ is applied again to the grown graph, but its communities are not adopted wholesale, which would forfeit the stability that makes an update preferable to a regeneration. They serve instead as evidence for a minimal edit of the existing outline: each new paper is placed in a home unit, and units are added, split, merged or moved only where the communities support it.

\paragraph{Writing.} A unit that receives new papers continues from its text by $\textsc{Extend}$ (Eq.~\ref{eq:write-rec}), and its final edit changes only what the new papers require. New, split and merged units are written from their papers as in Section~3.3, and a paper that moved is removed from its old unit. The opening and closing of each changed section are rewritten, and so are the abstract, introduction and conclusion. Only changed text is checked, unchanged sentences keep their recorded evidence.

\section{4 Experiments}
\label{sec:experiments}

\subsection{4.1 Datasets}
\label{sec:datasets}

\paragraph{Bloom-Eval.}
\citet{zhang2026bloom} show that the methods prior ASG work is mostly evaluated with, holistic LLM ratings of coverage, structure and relevance \citep{wang2024autosurvey} and reference-overlap rates \citep{yan2025surveyforge,liang2025surveyx}, are cognitively flat and unreliable: they quantify lower-order recall and leave analytical depth and synthesis unmeasured. Their Bloom-Eval benchmark evaluates surveys along the six cognitive levels of Bloom's taxonomy, separating format-level competence from analytical depth, synthesis and creation. It also limits how far each metric trusts a judge: most metrics are computed algorithmically or confine the model to extraction and matching, and only the three abstract dimensions are judged. We use its 20 survey topics, spanning computer and general sciences, as our primary benchmark.

\paragraph{ResearchQA.}
We also evaluate reader-facing quality, which a reference-based benchmark leaves partly open. ResearchQA \citep{yifei2026researchqa} distills survey articles across 75 research fields into research queries, each with a rubric of answer criteria (such as citing relevant work, giving explanations and describing limitations). A survey should let a reader answer its field's salient research questions, so each query is answered with the generated survey of its source topic as the only context, and we measure how many of the query's rubric items the answer covers. We take the source surveys in Natural Language Processing and Computer Vision, the two fields whose literature is most fully covered by open full-text repositories, which gives 63 topics with 99 queries.

\paragraph{Paper pools.}
For each topic, every system writes from the same pool: the papers cited by the topic's human-written survey, at most 100. With the pool fixed, the comparison is about generation rather than retrieval access.

\subsection{4.2 Evaluation Metrics}
\label{sec:metrics}

We report metrics at two levels: intrinsic metrics for the graph LiveSurvey builds, and end-to-end metrics for the generated survey.

\paragraph{Intrinsic metrics.}
Each sampled claim and edge is labeled independently by three annotators and resolved by majority vote. For claim extraction, we judge whether each claim is key and fully supported by the source page it is read from, giving extraction precision. For relation quality, we judge each stated relation against the sentence that states it and each shared relation against the key claims of its two papers, giving edge precision. For recall measurement, we follow the standard unbiased estimator for evaluating extraction systems under incomplete judgments~\citep{chaganty2017importance} to estimate the number of relations that the system misses.

\paragraph{End-to-end metrics.}
We adopt the Bloom-Eval benchmark's sixteen metrics, which span the six levels of Bloom's taxonomy. Level~1 (Memory) checks factual grounding: entity fidelity (EFid), factual consistency (FCons), and high-impact reference coverage (HIRC). Level~2 (Comprehension) checks citation faithfulness (CF), outline topic coverage (OTC), thematic balance (TBal), and thematic-focus similarity (TFSim). Level~3 (Application) checks document-structure integrity (DSI), framework application (FAP), and formatting integrity (FMI). Level~4 (Analysis) checks structural clarity score (SCS), shape consistency (SCons), and semantic tree similarity (STS). Level~5 (Evaluation) checks critical-analysis alignment (CAA). Level~6 (Creation) checks framework novelty (FNov) and research-outlook quality (ROQ). We refer to \citet{zhang2026bloom} for their definitions.

For ResearchQA, we follow \citet{yifei2026researchqa} and measure rubric-item coverage across six categories (citation, comparison, impact, limitation, example, and other). This captures reader-facing informativeness that reference-matching metrics do not. A survey can resemble a reference in form yet fail to answer the questions a researcher would actually ask. Both benchmarks are scored with Gemma-4-31B~\citep{team2026gemma}\footnote{\url{https://huggingface.co/google/gemma-4-31B-it}} as a judge.

\subsection{4.3 Baselines}
\label{sec:baselines}

We compare against a set of ASG systems spanning the dominant paradigms in the field: \textbf{AutoSurvey}~\citep{wang2024autosurvey}, the canonical template of retrieving, outlining and writing that most later work follows; \textbf{SurveyForge}~\citep{yan2025surveyforge}, which adds outline heuristics and memory-driven writing; \textbf{SurveyX}~\citep{liang2025surveyx}, which adds deep preprocessing and an attribute-tree outline; \textbf{SurveyGen}~\citep{bao2025surveygen}, which interleaves quality checks; \textbf{LLMxMapReduce-V2}~\citep{wang2025llm}, which scales to extremely long inputs by convolutional test-time scaling; \textbf{LiRA}~\citep{go2026lira}, a multi-agent review loop; and \textbf{MVSS}~\citep{liu2026mvss}, which composes a survey from complementary views. Each baseline runs from its original code. For a fair comparison, every system uses the same language model backbone and the same paper pool of each topic, and follows the same rule to write only from the given papers.

\subsection{4.4 Experiment Setup}
\label{sec:setup}

\paragraph{Models.}
Every system uses Qwen3-VL-235B-A22B~\citep{bai2025qwen3vltechnicalreport} for every generation step, and the same model answers the ResearchQA queries. LiveSurvey also uses BGE-M3~\citep{chen-etal-2024-m3} for the embeddings that select candidate pairs for shared relations. All models are served with vLLM 0.19.1 \citep{kwon2023efficientmemorymanagementlarge} and PyTorch 2.10 \citep{paszke2019pytorchimperativestylehighperformance} on \texttt{p4d.24xlarge} instances. 

\paragraph{Grounding rule.}
 The language model may have seen the human surveys of our topics during training, so a system could write from the model's own knowledge of a field instead of from the papers it is given. Every system is therefore instructed to use only what the given papers state, never to add facts, names, results or examples of its own. In each baseline, this rule is added to every step whose output becomes survey text, such as outlining, writing, revision and the abstract and introduction, but not to steps that only classify, rate or select papers; nothing else in its pipeline is changed.

\paragraph{Hyperparameter selection.}
All hyperparameters and instructions were fixed before evaluation on a small development set of three topics randomly sampled from the ResearchQA validation split, choosing the settings that perform best on it. Pools hold at most 100 papers, and each paper is written from at most 20 of its source pages. In Eq.~(\ref{eq:weight}), $\lambda_d$ is 4 for narrow and 2 for middle values, $\kappa=2$, and $\beta_{pq}$ adds 0.5 for each of builds-on, motivated-by and special-case-of, 0.25 for contrasts-with, analyzes and corroborates, and 0.1 for improves-on and uses, up to 1. Units hold at most $n_{\max}=10$ papers.

\subsection{4.5 Results}
\label{sec:results}

\subsubsection{Intrinsic Quality of the Graph.}
We evaluate the graph LiveSurvey builds on the development set, judging 200 items per graph element (Table~\ref{tab:intrinsic}). Precision is at least $.82$ for every element and recall at least $.79$; agreement (Krippendorff's $\alpha$) ranges from $.61$ for shared relations to $.71$ for key claims.

\begin{table}[t]
\centering
\small
\setlength{\tabcolsep}{5pt}
\begin{tabular}{@{}lcccc@{}}
\toprule
Graph element & P & R & F1 & $\alpha$ \\
\midrule
Key claims                  & .83 & -- & -- & .71 \\
Stated relations (untyped)  & .87 & .85 & .86 & .67 \\
Stated relations (typed)    & .82 & .80 & .81 & .65 \\
Shared relations            & .89 & .79 & .84 & .61 \\
\bottomrule
\end{tabular}
\caption{Intrinsic quality of LiveSurvey's graphs.}
\label{tab:intrinsic}
\end{table}

\subsubsection{End-to-End Quality on Bloom-Eval.}
Table~\ref{tab:bloom} reports the sixteen Bloom-Eval metrics, averaged over the twenty topics. LiveSurvey has the highest average ($.618$, against $.556$ for the strongest baselines, LiRA and SurveyX), leads on 12 of the 16 metrics, ties SurveyX on DSI, and scores higher than every individual baseline on at least 14 of the 16 metrics. Its lead is significant on eight metrics and on the average.

The design's targets show clear gains. In grounding, citation faithfulness (CF) reaches $.941$ against $.904$ for the best baseline, and factual consistency (FCons) $.125$ against $.115$, as every cited sentence is written from and checked against its source pages. Outline topic coverage (OTC) rises to $.485$ against $.427$, as sections come from communities of the graph. The higher levels also improve: critical-analysis alignment (CAA $.126$ against $.097$), framework novelty (FNov $.603$ against $.574$) and research-outlook quality (ROQ $.672$ against $.653$). LiveSurvey trails the best baseline on HIRC, TBal and SCons, by at most $.024$.

\begin{table*}[t]
\centering
\footnotesize
\setlength{\tabcolsep}{2.6pt}
\begin{tabular}{@{}lccccccccccccccccc@{}}
\toprule
& \multicolumn{3}{c}{L1: Memory} & \multicolumn{4}{c}{L2: Comprehension} & \multicolumn{3}{c}{L3: Application} & \multicolumn{3}{c}{L4: Analysis} & L5 & \multicolumn{2}{c}{L6: Creation} & \multirow{2}{*}{Avg} \\
\cmidrule(lr){2-4}\cmidrule(lr){5-8}\cmidrule(lr){9-11}\cmidrule(lr){12-14}\cmidrule(lr){15-15}\cmidrule(lr){16-17}
System & EFid & FCons & HIRC & CF & OTC & TBal & TFSim & DSI & FAP & FMI & SCS & SCons & STS & CAA & FNov & ROQ & \\
\midrule
AutoSurvey & \underline{.243} & .087 & .523 & .841 & .336 & .718 & .435 & .438 & .529 & .849 & .889 & .687 & .507 & .094 & .563 & .619 & .522 \\
SurveyForge & .224 & .109 & .534 & .774 & .364 & .695 & .411 & .750 & .552 & \underline{.938} & .877 & .760 & .568 & \underline{.097} & \underline{.574} & .621 & .553 \\
SurveyX & .188 & .109 & \textbf{\underline{.626}} & .759 & .377 & .682 & .465 & \textbf{\underline{1.00}} & .500 & .720 & .948 & .745 & .552 & .076 & .535 & .618 & \underline{.556} \\
SurveyGen & .208 & .100 & .487 & .876 & .387 & .697 & .431 & .250 & .493 & .935 & .976 & \textbf{\underline{.818}} & \underline{.578} & .086 & .488 & .512 & .520 \\
LLMxMapReduce-V2 & .188 & .088 & .537 & .650 & .357 & .692 & \underline{.470} & .362 & \underline{.554} & .818 & \underline{.982} & .794 & .544 & .086 & .550 & \underline{.653} & .520 \\
LiRA & .239 & \underline{.115} & .498 & \underline{.904} & .369 & .670 & .431 & .838 & .495 & .899 & .928 & .772 & .557 & .082 & .541 & .558 & \underline{.556} \\
MVSS & .195 & .114 & .567 & .763 & \underline{.427} & \textbf{\underline{.719}} & .462 & .250 & .531 & .872 & .930 & .815 & .575 & \underline{.097} & .513 & .463 & .518 \\
\textbf{LiveSurvey} & \textbf{.248} & \textbf{.125} & .623 & \textbf{.941}$^{\dagger}$ & \textbf{.485}$^{\dagger}$ & .706 & \textbf{.472} & \textbf{1.00} & \textbf{.565}$^{\dagger}$ & \textbf{.945} & \textbf{.995}$^{\dagger}$ & .794 & \textbf{.590}$^{\dagger}$ & \textbf{.126}$^{\dagger}$ & \textbf{.603}$^{\dagger}$ & \textbf{.672}$^{\dagger}$ & \textbf{.618}$^{\dagger}$ \\
\bottomrule
\end{tabular}
\caption{End-to-end quality on Bloom-Eval (16 metrics across six Bloom levels), averaged over three runs. \textbf{Bold} marks the best score in each column and \underline{underlined} numbers the best among baselines; $\dagger$ marks a lead over the best baseline that is significant under a paired Wilcoxon signed-rank test over topics ($p<0.05$).}
\label{tab:bloom}
\end{table*}

\subsubsection{Reader-Facing Quality on ResearchQA.}
Table~\ref{tab:researchqa} reports rubric-item coverage over the 63 NLP and CV topics (99 queries). LiveSurvey covers the most rubric items in every category, with an average of $.591$ against $.566$ for SurveyX, the strongest baseline. The lead is significant on citing relevant work ($.322$ against $.301$), comparison ($.629$ against $.601$), impact and limitations, and on the average; on examples and other items it is not.

\begin{table}[t]
\centering
\footnotesize
\setlength{\tabcolsep}{3pt}
\begin{tabular}{@{}lcccc@{}}
\toprule
Category & SurveyX & AutoSurvey & SurveyForge & \textbf{LiveSurvey} \\
\midrule
Citation    & .301 & .255 & .234 & \textbf{.322}$^{\dagger}$ \\
Comparison  & .594 & .567 & .601 & \textbf{.629}$^{\dagger}$ \\
Impact      & .607 & .622 & .528 & \textbf{.640}$^{\dagger}$ \\
Limitation  & .692 & .692 & .623 & \textbf{.711}$^{\dagger}$ \\
Example     & .686 & .659 & .641 & \textbf{.693} \\
Other       & .518 & .505 & .484 & \textbf{.550} \\
\textbf{Average} & .566 & .550 & .518 & \textbf{.591}$^{\dagger}$ \\
\bottomrule
\end{tabular}
\caption{Coverage on ResearchQA by rubric category. \textbf{Bold} marks the best score in each row; $\dagger$ marks a lead over the best baseline that is significant under a paired Wilcoxon signed-rank test over queries ($p<0.05$).}
\label{tab:researchqa}
\end{table}

\subsubsection{Living Updates.}
\label{sec:results-living}
For each Bloom-Eval topic, we hold out the $K$ most recent papers of its pool, build the base survey on the rest, and insert the held-out papers one at a time in publication order, each insertion triggering an update. After the $K$ updates the survey covers the whole pool, so we compare it with a survey regenerated from scratch on that pool. A single update takes 4\% of the input and output tokens and a quarter of the time of a LiveSurvey regeneration, and scores $.622$ on Bloom-Eval against $.618$ (Table~\ref{tab:living}). A LiveSurvey run reads ten times more input tokens than SurveyX yet takes a third of the time: input tokens are processed much faster than output tokens are generated, and most steps run in parallel across papers, sentences and units. As papers accumulate, the score stays within $.012$ of the regeneration: after 5, 10 and 20 updates it is $.608$, $.606$ and $.612$, against $.556$ for SurveyX. The share of text changed grows from 7\% after one update to 58\% after twenty, and the outline changed only at $K=20$ (one new unit). Computed from these per-run costs, keeping a survey current over 20 new papers takes 3.9 hours, against 39.4 hours for regenerating SurveyX each time, with fewer input tokens (70.7M against 74.6M) and a quarter of the output tokens.

\begin{table}[t]
\centering
\footnotesize
\setlength{\tabcolsep}{4pt}
\begin{tabular}{@{}lccc@{}}
\toprule
& LiveSurvey & LiveSurvey & SurveyX \\
& (update) & (regen) & (regen) \\
\midrule
Input tokens (M)  & 1.62 & 38.26 & 3.55 \\
Output tokens (K) & 39   & 989   & 323 \\
Clock time (min) & 9.7  & 38.7  & 112.5 \\
Bloom-Eval       & .622 & .618  & .556 \\
\bottomrule
\end{tabular}

\begin{tabular}{@{}lcccc@{}}
\toprule
Updates $K$          & 1    & 5    & 10   & 20 \\
\midrule
Bloom-Eval           & .622 & .608 & .606 & .612 \\
Text changed         & 7\%  & 37\% & 44\% & 58\% \\
\bottomrule
\end{tabular}
\caption{Living updates (20 Bloom-Eval topics). Top: cost and quality of one update. Bottom: quality and share of text changed after $K$ updates.}
\label{tab:living}
\end{table}

\subsubsection{Ablation Study.}
\label{sec:results-ablation}
We ablate the components that distinguish our design (Table~\ref{tab:ablation}): writing without the stated relations, replacing the graph-based structure with an outline written by the language model, writing papers in pool order instead of topological order, writing without the source pages, and removing the page check. Removing any component lowers both scores, but the two benchmarks respond to different components. Bloom-Eval, whose higher levels measure analytical depth, synthesis and creation, drops most without the stated relations ($.564$ against $.618$), which supply the comparisons between papers. ResearchQA drops most without the graph-based structure ($.553$ against $.591$), the only variant that falls below the best baseline ($.566$). Writing papers in pool order costs $.043$ on Bloom-Eval but only $.006$ on ResearchQA: the papers and their claims are the same, so the questions the survey answers barely change, while it reads less coherently. Writing from key claims instead of source pages lowers both scores ($.040$ and $.015$). Removing the page check also lowers ResearchQA ($.014$), so checking does not trade coverage for faithfulness: a failing sentence is first narrowed to what its pages support and removed only if that fails.

\begin{table}[t]
\centering
\footnotesize
\setlength{\tabcolsep}{4pt}
\begin{tabular}{@{}lcc@{}}
\toprule
Variant & Bloom-Eval & ResearchQA \\
\midrule
LiveSurvey                    & .618 & .591 \\
\;$-$ stated relations        & .564 & .569 \\
\;$-$ graph-based structure   & .584 & .553 \\
\;$-$ topological order       & .575 & .585 \\
\;$-$ source pages            & .578 & .576 \\
\;$-$ page check              & .594 & .577 \\
\bottomrule
\end{tabular}
\caption{Ablation of LiveSurvey's components (Bloom-Eval and ResearchQA averages over all topics).}
\label{tab:ablation}
\end{table}

\subsection{4.6 Human Preference Evaluation}
\label{sec:validation}

\begin{figure}[t]
\centering
\includegraphics[width=\columnwidth]{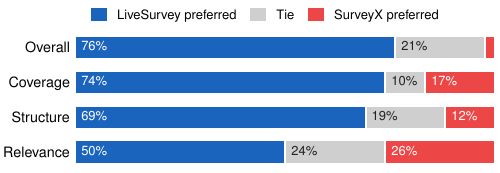}
\caption{Human preference between LiveSurvey and SurveyX on 42 topics.}
\label{fig:human}
\end{figure}

We conduct a blind pairwise human evaluation on the holistic metrics introduced by AutoSurvey~\citep{wang2024autosurvey}:
\begin{itemize}
    \item \emph{Coverage}: how fully the survey covers the key and peripheral parts of its topic;
    \item \emph{Structure}: how logically its sections are organized and connected;
    \item \emph{Relevance}: how closely it stays on topic, without digressions.
\end{itemize}
As \citet{zhang2026bloom} point out, these dimensions saturate and are opaque under absolute scoring, which is why we do not use them as main metrics; they remain meaningful for pairwise preferences, where one survey is simply judged better than the other. On 42 topics, sampled from half of each of Bloom-Eval and ResearchQA, each rater sees two surveys for the topic in random, anonymized order and judges which is better on each dimension and overall; each pair is judged by three domain-expert raters. We compare against SurveyX, the strongest baseline on ResearchQA and tied for strongest on Bloom-Eval, and report the win, tie and loss rates of LiveSurvey per dimension (Figure~\ref{fig:human}). Raters prefer LiveSurvey overall in 76\% of judgments and SurveyX in 2\%. LiveSurvey is preferred on every dimension, with the smallest margin on relevance (50\% against 26\%). Raters agree on 86\% of judgments.

\section{5 Related Work}
\label{sec:related}

\paragraph{Automatic survey generation.}
Most ASG systems follow the template of retrieving, outlining and writing established by AutoSurvey~\citep{wang2024autosurvey} and refine one of its stages. On the writing and structuring side, SurveyForge~\citep{yan2025surveyforge} improves outline construction and reuses earlier content via a memory, SurveyGen~\citep{bao2025surveygen} interleaves quality checks, LiRA~\citep{go2026lira} emulates the human review loop with specialized agents, SurveyX~\citep{liang2025surveyx} adds deep preprocessing and attribute-tree extraction, MVSS~\citep{liu2026mvss} composes a survey from complementary views, and LLMxMapReduce-V2~\citep{wang2025llm} scales to long inputs with a map-reduce pipeline; agentic and iterative variants continue this line~\citep{liu2025agentic}. Structure is typically imposed by a separately generated outline from paper content \citep{wang2024autosurvey,liang2025surveyx} or citation links~\citep{hu2024taxonomy}, none of which encode \emph{how} two works relate. We invert the shared design by deferring compression into an explicit typed relation graph.

\paragraph{Concurrent graph-based work.}
Two concurrent systems also build a typed graph for survey generation. The closest, DeepSurvey~\citep{yang2026deepsurvey}, extracts typed cross-paper relations but uses them as per-cluster \emph{evidence context} that deepens content within an outline-driven writer. SurveyGraph~\citep{yuan-etal-2026-surveygraph} builds a Methods-Entity Knowledge Graph of methods, tasks, datasets, metrics, models and innovations, and uses it for core-paper discovery, outlining, retrieval and narrative synthesis. In LiveSurvey, the graph controls the writing, from the structure and the writing order to the check of every cited sentence and the updates in place, which we evaluate. As both systems are concurrent, we cite rather than compare them.

\paragraph{Evaluation, grounding and maintenance.}
Early ASG work was scored with holistic LLM ratings of coverage, structure and relevance~\citep{wang2024autosurvey} or reference-overlap and citation-accuracy metrics~\citep{yan2025surveyforge,liang2025surveyx}. Later work documents that such surveys hallucinate or misattribute citations~\citep{asai2024openscholar} and that perceived quality diverges from verifiable quality~\citep{zhang2025hiscibench}, and warns of the scholarly cost of unchecked generation~\citep{ma2026toward,lin2026stop}; dedicated benchmarks followed~\citep{sun2025surveybench,zhao2025surveyeval}, and we adopt Bloom-Eval~\citep{zhang2026bloom} and ResearchQA~\citep{yifei2026researchqa}. Related-work generation for a single paper~\citep{li-etal-2022-corwa,docekal2024oarelatedwork,liu2025select}, including graph reasoning~\citep{li2026grasp}, is one-shot and paper-scoped. Work on citation grounding and attribution~\citep{gao2023enabling,lauscher2022multicite} motivates our evidence-anchored design, and the need to keep reviews current has been argued directly~\citep{fok2025toward,lin2026stop}; the one system targeting maintenance freezes a human structure and appends summaries~\citep{mumcu2026agentic}, whereas ours can revise the relations and structure themselves.

\paragraph{Graph-based retrieval and summarization.}
GraphRAG~\citep{edge2024local} partitions an entity graph built from text chunks into communities for query-focused summarization, LightRAG~\citep{guo2024lightrag} pairs dual-level entity/relation retrieval for long-form question answering, and HippoRAG~\citep{gutierrez2024hipporag} runs personalized PageRank over an open knowledge graph for multi-hop retrieval. These systems use the graph as a retrieval index; our graph fixes the survey's structure, the order in which papers are written and the relations each statement draws on.

\section{6 Conclusion}

We recast automatic survey generation as building and maintaining a typed relation graph over papers, inverting the prior paradigms that discard inter-paper structures. Nodes are papers with the key claims they make, and edges are the relations a paper states about the works it cites, each with its sentence, and what two papers share. This one representation organizes the survey from the graph's communities, grounds each comparison in what a paper itself says, and, because it is an explicit graph rather than fixed text, turns keeping the survey current into a local update rather than a regeneration. Every cited sentence is checked against the source pages of the papers it cites, and the pages that support it are kept as its evidence. On Bloom-Eval and ResearchQA, LiveSurvey's surveys have the highest average score among the systems compared, and an update with a new paper takes a small fraction of the tokens and time of a regeneration at the same quality. Toward fully living surveys, future work includes handling revised and retracted sources and shifts in a field's consensus, as well as extending the relation schema, broadening the corpus beyond open repositories, and enriching the writing stage, all of which can build directly on this representation.

\bibliography{aaai2027}


\end{document}